\documentclass[11pt]{article}

\usepackage[preprint]{acl}

\usepackage{times}
\usepackage{latexsym}

\usepackage[T1]{fontenc}

\usepackage[utf8]{inputenc}

\usepackage{microtype}

\usepackage{inconsolata}

\usepackage{graphicx}

\usepackage{booktabs}
\usepackage{multirow}
\usepackage{array}
\usepackage{xcolor}
\usepackage{tikz}
\usetikzlibrary{shapes.geometric, arrows.meta, positioning, fit, backgrounds, calc}

\usepackage{booktabs}
\usepackage{listings}
\usepackage[most]{tcolorbox}
\tcbuselibrary{listings,breakable,skins}
\tcbset{promptbox/.style={
  breakable, enhanced, listing only,
  listing options={
    basicstyle=\ttfamily\scriptsize,
    breaklines=true, breakatwhitespace=true,
    breakautoindent=false, breakindent=0pt,
    columns=fullflexible, keepspaces=true,
    showstringspaces=false, upquote=true,
    extendedchars=true, inputencoding=utf8,
    aboveskip=0pt, belowskip=0pt,
    literate={—}{{-{}-}}2 {“}{{"}}1 {”}{{"}}1 {‘}{{'}}1 {’}{{'}}1,
  },
  colback=gray!3, colframe=gray!55, boxrule=0.5pt, arc=2pt,
  left=5pt, right=4pt, top=3pt, bottom=3pt,
  fonttitle=\bfseries\small, coltitle=black,
  colbacktitle=gray!16, titlerule=0pt,
  attach boxed title to top left={xshift=6pt, yshift=-2pt},
  boxed title style={colback=gray!16, boxrule=0pt, arc=1pt},
}}
\usepackage{enumitem}
\setlist[itemize]{leftmargin=1.1em, itemsep=1pt, topsep=2pt, parsep=0pt, partopsep=0pt}
\setlist[enumerate]{leftmargin=1.1em, itemsep=1pt, topsep=2pt, parsep=0pt, partopsep=0pt}

\title{From Vague to Precise: Natural Language Policy Disambiguation\\via Schema-Grounded Exploration}

\author{
  Wanyu Du \quad Sandesh Swamy \quad Min Bai \\
  AWS AI Labs \\
  \texttt{\{dwanyu, sanswamy, baimin\}@amazon.com}
}

\begin{document}
\maketitle

\begin{abstract}
Natural language (NL) policy authoring systems translate NL policies into domain-specific languages (DSLs) for automated enforcement, providing an important safety layer for AI agents.
However, NL policy statements are often ambiguous: in \textit{``Deny large refunds''} the action to take is clear, but what counts as \textit{large} is left open. It admits multiple valid interpretations, such as \textit{``\texttt{amount} > \$10{,}000''} or \textit{``\texttt{amount} > \texttt{max\_daily\_amount}''}, each yielding a different enforcement outcome.
Most systems either commit to a single translation and risk misalignment with user intent, or reject the input without actionable feedback.
We present a two-stage disambiguation system that detects ambiguous policies and generates schema-grounded candidates to guide users toward their intended interpretation.
For evaluation, we introduce an ambiguity taxonomy and a schema-grounded data generation framework that synthesizes a benchmark of 2K policies.
We compare our system against two baselines that mirror how current systems behave: \textit{best-guess translation} and \textit{direct rejection}.
Empirical experiments show that best-guess translation silently mistranslates 44.3\% of ambiguous statements, while direct rejection is safe but declines nearly all of them.
Our system holds mistranslation to 12.1\% and recovers the intended interpretation for 84.3\% of ambiguous statements, giving the highest net task utility (0.74, versus 0.53 for best-guess translation and 0.56 for direct rejection).
\end{abstract}

\section{Introduction}
As AI agents \citep{openai2025governing,anthropic_2026_building_trusted_ai} are increasingly deployed in enterprise settings, they enable non-technical users to specify operational policies in natural language: defining what an agent can and cannot do, under what conditions, and for which resources \citep{zwerdling-etal-2025-towards}.
These natural language (NL) policies are then translated into a domain-specific language (DSL) \citep{wang2025agentspeccustomizableruntimeenforcement} that  can be automatically enforced at agent runtime, keeping agent behavior safe and controllable. 
This NL-to-DSL paradigm underlies a growing range of applications, such as access-control systems
\citep{cutler2024cedar}, database query interfaces \citep{saparina-lapata-2025-disambiguate}, code generation agents \citep{inan-etal-2025-identifying}, and enterprise agentic workflows \citep{wang-etal-2024-learning,wang2026lean4agent}.

\begin{figure}[t]
\centering
\includegraphics[width=\columnwidth]{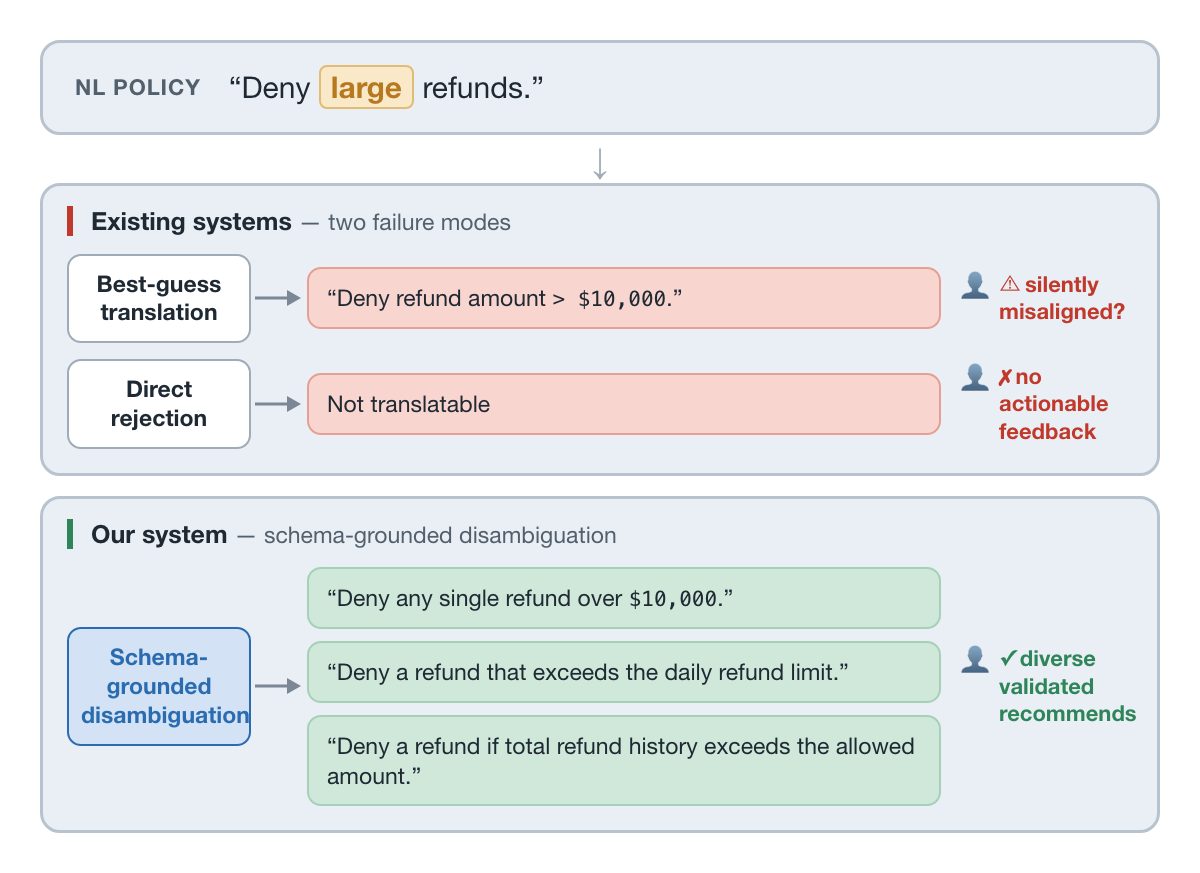}
\caption{Existing systems either silently commit to one interpretation (best-guess) or directly reject the ambiguous policy. Our system generates diverse schema-grounded candidates and guides users towards their intended interpretation.}
\label{fig:motivation}
\vspace{-12px}
\end{figure}

A fundamental challenge in this paradigm is \textbf{ambiguity}: while natural language is inherently flexible and context-dependent, DSLs require every policy to be precise and unambiguous so the system can enforce it deterministically.
As shown in Figure \ref{fig:motivation}, the policy \textit{``Deny large refunds.''} is ambiguous because ``large refunds'' can map to several distinct DSL conditions, such as \textit{``\texttt{amount} > \$10{,}000}'', \textit{``\texttt{amount} > \texttt{max\_daily\_amount}''}, or \textit{``\texttt{amount} > \texttt{total\_refund\_amount}''}, each yielding a different enforcement outcome.
Silently committing to the wrong interpretation risks over-permissive enforcement, which lets fraudulent refunds through, or over-restrictive enforcement, which blocks legitimate actions.
    
\begin{figure*}[t]
\centering
\includegraphics[width=\textwidth]{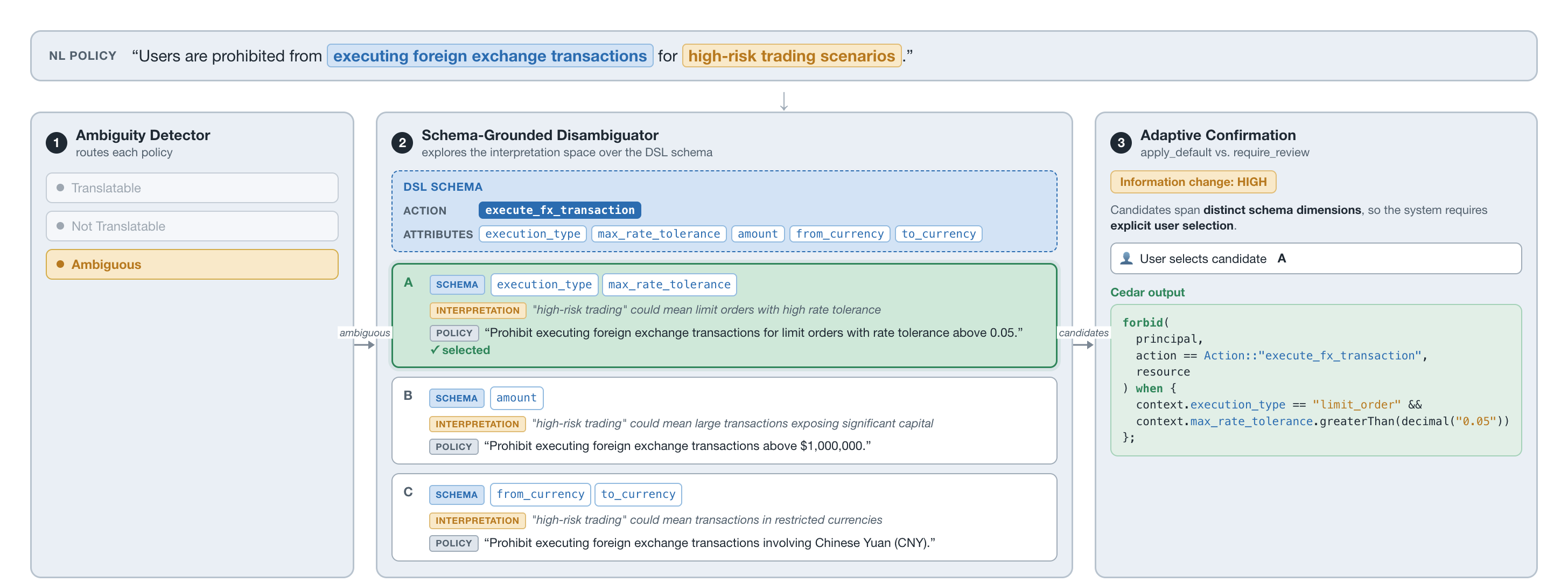}
\caption{Overview of the two-stage disambiguation system. Stage~1 routes each policy as translatable, ambiguous, or not translatable. Stage~2 explores the DSL schema to generate semantically distinct candidate rewrites, then applies adaptive confirmation before translating the selected candidate to an enforceable Cedar policy.}
\label{fig:pipeline}
\end{figure*}

Existing systems handle ambiguous policies in one of two unsatisfactory ways: (1) \emph{best-guess translation}, silently choosing the most likely interpretation and risking misalignment with user intent; or (2) \emph{direct rejection}, classifying the policy as not translatable and leaving users with no actionable feedback. 
A third option is to ask clarifying questions \citep{zhang-choi-2025-clarify}.
These users are business experts who know which refunds they intend to limit, but a clarifying question asks them for the schema attribute that encodes it, which is developer-facing knowledge they typically lack, making such conversation frustrating rather than helpful.
Crucially, none of these approaches leverage a key available signal: the \emph{schema} of the target DSL, which defines the entities, attributes, and values in the domain and thereby constrains the space of meaningful interpretations.

Instead, we take a \textbf{query rewriting} approach \citep{tanjim-etal-2025-disambiguation,deng-etal-2023-prompting}: given the DSL schema, we enumerate semantically distinct, unambiguous rewrites of the policy and present them in non-technical terms for selection, shifting the user's burden from producing technical details to recognizing which rewrite matches their intent. 
As illustrated in Figure \ref{fig:pipeline}, our \textbf{schema-grounded disambiguator} generates candidates by exploring schema-consistent interpretations rather than fixed, type-specific ambiguity templates \citep{niwa-iso-2024-ambignlg}, and thus generalizes across ambiguity types, including patterns unseen during development. 
To avoid overwhelming users, our system applies \textbf{adaptive confirmation} to offer a default recommendation when the candidates ground on same schema attributes and prompts explicit selection when they diverge substantially.
Our goal is to reduce both mistranslations and the friction of resolving them, not to remove the human expert from the loop. 
We instantiate and evaluate our framework on Cedar \citep{cutler2024cedar}, a formally analyzed DSL used in production access-control systems \citep{aws_verified_permissions_2023}, where interpretations are well-bounded within the schema and ambiguity carries direct security consequences.

A key challenge in evaluating NL policy disambiguation is the lack of real-world data: to our knowledge, no public dataset of ambiguous NL-to-DSL policies exists, and human annotation is expensive at scale. 
We address this with a taxonomy-driven data generation framework: guided by a six-category ambiguity taxonomy, the framework enriches DSL schemas with semantically related attributes and prompts an LLM to produce policies that exploit different types of ambiguity, yielding ambiguous policies at scale without manual annotation (Figure \ref{fig:data_pipeline}).

Our contributions are as follows:
\begin{enumerate}
  \item A \textbf{two-stage system} combining ambiguity detection with schema-grounded disambiguation to produce enforceable NL policies (\S~\ref{sec:system}).
  \item A \textbf{data generation framework} that enriches DSL schemas to produce diverse ambiguous policies across a six-category taxonomy for benchmarking (\S~\ref{sec:dataset}).
  \item Conduct empirical experiments to show that our system achieves the best safety-utility trade-off, reaching the highest net task utility (0.74, versus 0.53 for best-guess translation and 0.56 for direct rejection), recovers user intent in 84.3\% of cases with 87.8\% translatability, and reduces confirmation burden by 88.7\% (\S~\ref{sec:results}).
\end{enumerate}

\section{Related Work}
\label{sec:related}
\paragraph{Disambiguation in NLP.}
A rich body of work addresses disambiguation in natural language understanding.
\citet{niwa-iso-2024-ambignlg} proposed AmbigNLG, a six-category taxonomy for instruction ambiguity in NLG tasks, and a framework that appends category-specific clarifications to original instructions rather than rewriting them.
\citet{kim-etal-2024-aligning} introduced Alignment with Perceived Ambiguity (APA), which uses information gain between original and self-disambiguated queries to measure model-perceived ambiguity, and fine-tunes models to generate clarification requests when ambiguity is detected.
Closest to our work, \citet{saparina-lapata-2025-disambiguate} proposed ``Disambiguate First, Parse Later'' for text-to-SQL translation: generating NL interpretations of ambiguous questions before translating to SQL queries.
They show that prior LLMs exhibit strong biases toward preferred interpretations, missing valid alternatives.
Our approach similarly separates disambiguation from translation, but operates in a different domain where disambiguation has direct safety and security consequences, and generates schema-grounded rewrites for user selection rather than asking clarifying questions.

\paragraph{LLM Agents Under Ambiguous Instructions.}
\citet{wang-etal-2024-learning} identified four types of unclear user instructions for LLM tool use (missing key information, multiple references, errors, beyond-capability), and proposed Ask-when-Needed (AwN) prompting that detects flaws before generating API calls.
\citet{vijayvargiya2026ambigswe} showed that coding agents working on underspecified software engineering tasks benefit substantially from interactive clarification, but hardly detect when to ask clarification even with explicit prompting.
Both works rely on clarifying questions and report that models struggle to decide when to ask. Our two-stage design instead pairs an explicit ambiguity detector, which handles the "when to ask" decision, with schema-grounded rewrites that turn clarification into a selection task, offering a new approach to disambiguate user instructions.

\section{Background and Problem Definition}
\label{sec:background}
\paragraph{Ambiguous Policy.}
We define an NL policy as \textbf{ambiguous} when it admits several valid interpretations, and each interpretation yields a DSL policy with a different enforcement outcome. This ambiguity can arise from vague terms, underspecified conditions, or unclear logical relationships.


\paragraph{Cedar Policy Language.}
A Cedar policy contains three parts: an \emph{effect} that is either \texttt{permit} or \texttt{forbid}; a \emph{scope} that constrains which \texttt{principal} (who is acting), \texttt{action} (what operation), and \texttt{resource} (acted upon) the policy governs; and optional \texttt{when}/\texttt{unless} \emph{conditions} that test attributes of those entities and of the request context. A separate \emph{schema} declares the valid entity types, their attributes, and the available actions, which bounds the space of requests a policy can enforce. Cedar then decides each request deterministically, allowing it only when some \texttt{permit} policy matches and no \texttt{forbid} policy does. Because this expressiveness is bounded (Appendix~\ref{sec:cedar_limits} details what Cedar cannot express), an NL policy may be ambiguous both within the set of expressible translations and at the boundary of what Cedar can represent; our taxonomy (Section~\ref{sec:taxonomy}) organizes ambiguity along these lines.


\begin{figure*}
    \centering
    \includegraphics[width=\linewidth]{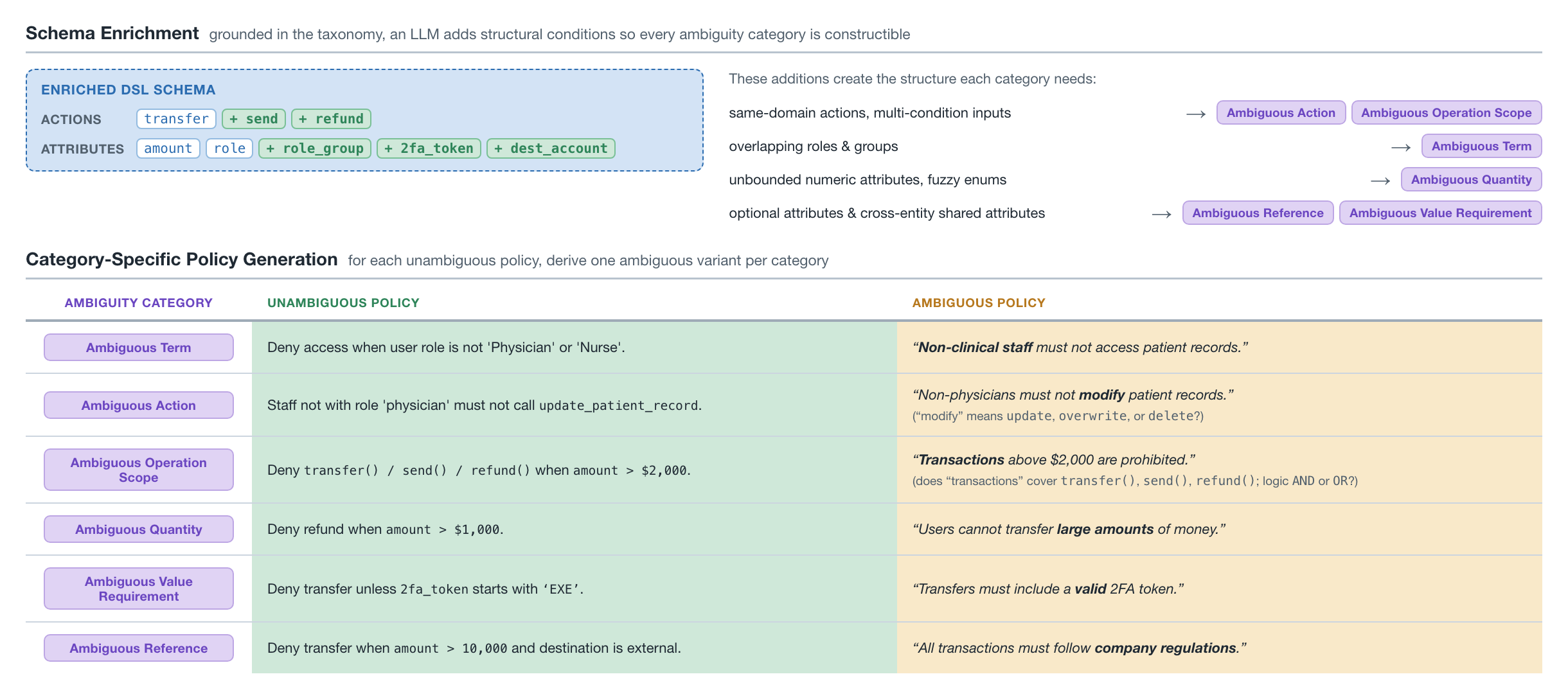}
    \caption{Overview of the taxonomy-driven data generation pipeline. Schema enrichment augments a base DSL schema with structural elements that make each ambiguity category constructible; category-specific policy generation then derives an ambiguous variant of each unambiguous policy for every category in the taxonomy.}
    \label{fig:data_pipeline}
\end{figure*}

\section{Two-Stage Disambiguation System}
\label{sec:system}
Our system separates the disambiguation problem into two components:
an \emph{ambiguity detector} that determines whether a policy requires disambiguation,
and a \emph{policy disambiguator} that generates schema-grounded candidates for ambiguous cases.
Figure~\ref{fig:pipeline} illustrates the full pipeline.

\subsection{Stage 1: Ambiguity Detection}

The ambiguity detector classifies each NL policy into one of three categories:
\begin{itemize}
  \item \textbf{Translatable}: the policy is precise enough to be directly translated to the target DSL;
  \item \textbf{Ambiguous}: the policy contains vague or underspecified language that can lead to multiple valid DSL translations, each with distinct enforcement outcome;
  \item \textbf{Not Translatable}: the policy describes concepts that the target DSL cannot express regardless of disambiguation (out of scope for the target DSL).
\end{itemize}
The ambiguity detector serves two purposes: (1) it reduces cost and latency by routing only genuinely ambiguous policies to the disambiguation stage; and (2) it reduces silent mistranslation, since an ambiguous policy that skips disambiguation may yield a DSL policy misaligned with user intent.

\subsection{Stage 2: Policy Disambiguation with Adaptive Confirmation}

The policy disambiguator takes an ambiguous NL policy and DSL schema as input and outputs a structured result containing:
(1) an \emph{information change assessment} (low/high), indicating how much information was added during disambiguation;
(2) a \emph{user handling recommendation} (\texttt{apply\_default} or \texttt{require\_review});
and (3) a set of \emph{disambiguation candidates}, each specifying which schema attributes are referenced, a natural language interpretation explaining how the ambiguity is resolved, and the concrete disambiguated policy.

\paragraph{Semantic Space Exploration.}
The disambiguator explores the interpretation space defined by the DSL schema: which attributes could be referenced, what logic operations could apply, and how conditions could combine. Grounding in the schema rather than type-specific ambiguity templates produces semantically diverse candidates.

\paragraph{Adaptive Confirmation.}
Showing candidates for every policy would cause user fatigue, so the system decides when to ask for confirmation. Rather than thresholding an uncertainty score \citep{malinin2021uncertainty}, the system checks whether the candidate interpretations ground on the same schema attributes or on different ones. When all interpretations ground on the same attributes, information change is low and the disambiguator recommends \texttt{apply\_default}: the risk of misaligning with user intent is limited, so the most likely policy is recommended directly to guide the user in writing a schema-validated policy. When the interpretations ground on different attributes, information change is high and the disambiguator recommends \texttt{require\_review}, presenting all interpretations for the user to choose rather than silently committing to an interpretation that may not match user intent.


\section{Dataset Construction}
\label{sec:dataset}
\subsection{Ambiguity Taxonomy}
\label{sec:taxonomy}
We organize NL policy ambiguity into six categories, each capturing a distinct policy element that can be underspecified; we refined these categories iteratively and validated them through human annotation (detailed in Appendix~\ref{sec:annotation_details}).
The categories span the \emph{entity} (\texttt{Ambiguous Term}), the \emph{operation} (\texttt{Ambiguous Action}, \texttt{Ambiguous Operation Scope}), the \emph{condition values} (\texttt{Ambiguous Quantity}, \texttt{Ambiguous Value Requirement}), and \emph{external references} (\texttt{Ambiguous Reference}). Table~\ref{tab:taxonomy} gives a description and an unambiguous/ambiguous example pair for each category.

\subsection{Data Generation Pipeline}\label{sec:data_pipeline}

Evaluating disambiguation requires ambiguous policies that cover every category in our taxonomy.
We generate them in two stages (Figure~\ref{fig:data_pipeline}), starting from base DSL schemas drawn from seven real-world agent use cases\footnote{\url{https://github.com/cedar-policy/cedar-examples/tree/release/4.12.x/cedar-example-use-cases}}.

\paragraph{Stage 1: Schema Enrichment.}\label{sec:schema_enrich}
Real-world DSL schemas often lack the structural complexity some ambiguity categories require. A schema with only one action per domain, for example, cannot produce an \texttt{Ambiguous Action} policy.
We therefore prompt an LLM to add the elements each category needs: same-domain actions and multi-condition inputs (\texttt{Ambiguous Action}, \texttt{Ambiguous Operation Scope}), overlapping roles/groups (\texttt{Ambiguous Term}), unbounded numeric fields and fuzzy enums (\texttt{Ambiguous Quantity}), and optional or cross-entity shared attributes (\texttt{Ambiguous Reference}, \texttt{Ambiguous Value Requirement}).

\paragraph{Stage 2: Category-Specific Policy Generation.}
For each enriched schema, we prompt an LLM to generate $N=20$ unambiguous NL policies that use the newly added elements.
A second LLM call then rewrites each policy into one ambiguous variant per category.


\section{Experiments}
\label{sec:results}
\subsection{Experimental Setup}

\paragraph{Dataset.}
We evaluate on the benchmark produced by our generation pipeline (\S~\ref{sec:dataset}): \textbf{2{,}360 policies} (\textbf{1{,}015 ambiguous}, \textbf{1{,}227 translatable}, \textbf{118 not translatable}) spanning two domains (finance and healthcare), with approximately 170 ambiguous policies per category and Cedar as the target DSL. Each ambiguous policy is labeled with its ambiguity category.

\paragraph{Evaluation Settings.}
We evaluate across three settings to isolate the contribution of each system component:
\begin{itemize}
  \item \textbf{Best-Guess Translation}: the policy is passed directly to the translator without explicit ambiguity detection, representing the baseline behavior.
  \item \textbf{Direct Rejection}: the ambiguity detector classifies policies as Translatable/Ambiguous/Not Translatable, but detected ambiguous policies are directly rejected with a generic error message rather than being disambiguated.
  \item \textbf{Full System}: the complete pipeline with ambiguity detection, schema-grounded disambiguation, and adaptive confirmation (\S~\ref{sec:system}).
\end{itemize}
Appendix~\ref{sec:setup_details} gives the detailed model and evaluation setting configurations.

\begin{table}[t]
\centering
\small
\resizebox{\columnwidth}{!}{
\begin{tabular}{lccc}
\toprule
\textbf{Label $\downarrow$ / Pred $\rightarrow$} & Translatable & Ambiguous & Not transl. \\
\midrule
Translatable      & 1185 & 31  & 11  \\
Ambiguous         & 287  & 614 & 114 \\
Not translatable  & 0    & 99  & 19  \\
\bottomrule
\end{tabular}
}
\caption{Confusion matrix for the ambiguity detector over translatable (1{,}227), ambiguous (1{,}015), and not-translatable (118) policies. All 118 not-translatable policies are withheld from translation, but the detector routes most of them under \emph{ambiguous} rather than \emph{not translatable}, which keeps their strict per-class accuracy low without affecting safety. Binary translatable-vs-rest accuracy 0.861; three-way accuracy 0.770.}
\label{tab:detector_3way}
\end{table}

\subsection{RQ1: Does Explicit Ambiguity Detection Reduce Mistranslation Risk?}
\label{sec:rq1}

We frame our first research question (RQ1) as a utility versus safety trade-off problem, and test the end-to-end performance of the three evaluation settings above.
Because translatable policies have a single ground truth while ambiguous ones do not, we score the two subsets with different procedures: an SMT-based equivalence check\footnote{\url{https://github.com/cedar-policy/cedar/tree/main/cedar-policy-symcc}} against the ground truth for translatable policies, and an LLM-as-judge for ambiguous ones. 
For the end-to-end performance, we report three metrics (full definitions and evaluation protocol in Appendix~\ref{sec:metric_defs}): \textbf{Translation Success Rate} (utility, over the translatable subset), \textbf{Mistranslation Rate} (safety, the fraction of \emph{all} ambiguous policies that are silently mistranslated), and \textbf{Net Task Utility} ($+1$ for a correct translation, $-1$ for a mistranslation, $0$ for a safe decline, averaged over all policies).


\paragraph{Ambiguity detector performance.}
The detector reaches 0.861 accuracy on the translatable-versus-rest decision and 0.770 on the three-way classification. It recovers the \emph{translatable} class with 0.966 recall and 0.805 precision, so it rarely blocks a policy it could have translated directly. The \emph{ambiguous} class is harder: precision is 0.825 but recall is 0.605, where 287 of the 1{,}015 ambiguous policies are directly passed to the translator and translated at a best guess (Table~\ref{tab:detector_3way}). Because Mistranslation Rate is computed over \emph{all} ambiguous policies, these false negatives are counted in rather than assumed away. The detector never makes the worst version of the mistake: it routes \textbf{none} of the 118 not-translatable policies to the translator, but it routes most of them under \emph{ambiguous} rather than \emph{not translatable}, which keeps their strict per-class accuracy low without affecting safety. Deciding whether a policy should not be directly translated is therefore reliable, while pinpointing \emph{why} is harder.

\paragraph{End-to-end performance.} 
All settings perform on the directly-translatable subset almost identically (TSR 0.942--0.945; Table~\ref{tab:detector_results}) and diverge only on ambiguous policies. \textbf{Best-Guess Translation} translates every policy blindly, silently mistranslating 44.3\% of ambiguous ones. \textbf{Direct Rejection} is the safest (5.8\% MR) but declines nearly all ambiguous policies, so its Net Task Utility (0.560) barely exceeds Best-Guess (0.529). \textbf{Full System} instead disambiguates each ambiguous policy into a concrete interpretation, holding mistranslation to 12.1\% while attaining the highest Net Task Utility (0.738), the best safety-utility trade-off of the three.

A per-category breakdown (Figure~\ref{fig:mr_by_category}; full numbers in Appendix~\ref{sec:per_category}) shows \textbf{Full System} reduces mistranslation in every category, most sharply where \textbf{Best-Guess Translation} errs most (Ambiguous Quantity, 62.7\% to 12.7\%), turning mistranslations into correct translations rather than direct rejections. The exception is Ambiguous Reference, the hardest category, where it declines or flags most policies (72.2\%), trading utility for safety.

\begin{figure*}[t]
    \centering
    \includegraphics[width=\linewidth]{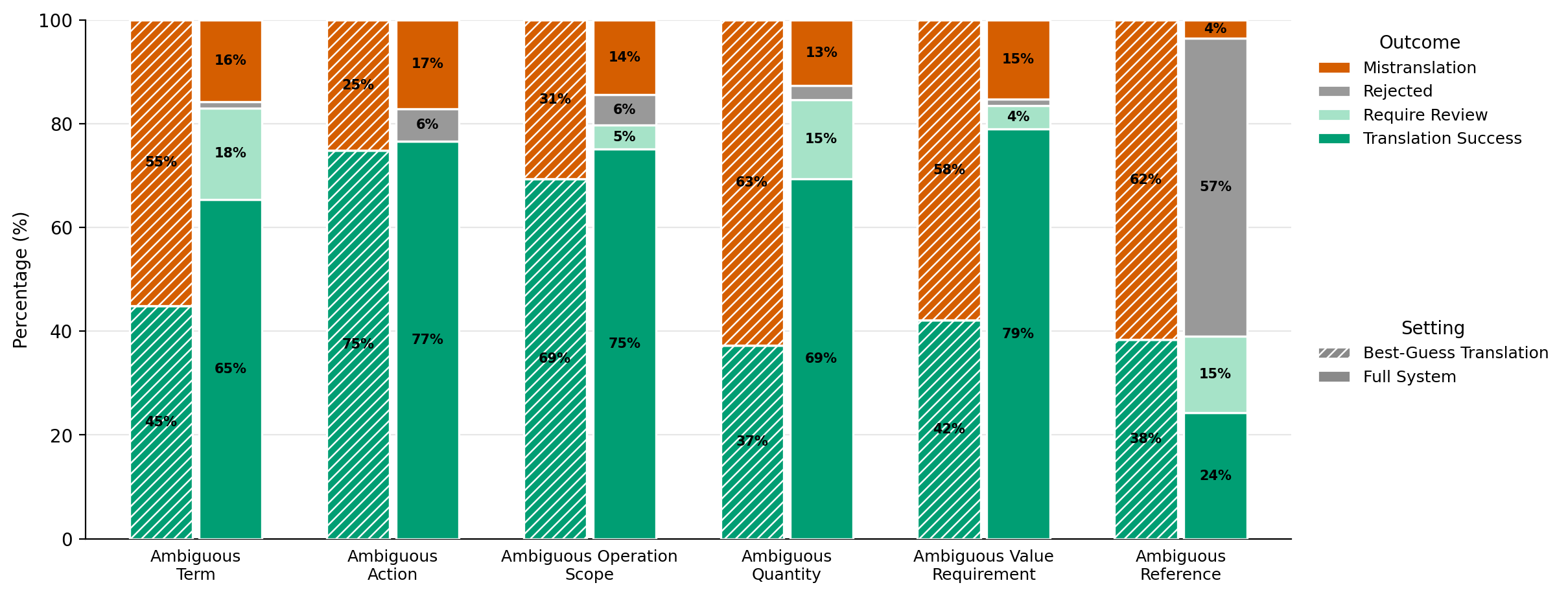}
    \caption{System output distribution on the ambiguous subset by ambiguity category, comparing \textbf{Best-Guess Translation} (hatched) and \textbf{Full System} (solid). Each bar splits a category's ambiguous policies into translation success, require review, rejected, and mistranslation.}
    \label{fig:mr_by_category}
\end{figure*}

\begin{table}[t]
\centering
\small
\setlength{\tabcolsep}{4pt}
\begin{tabular}{lccc}
\toprule
\textbf{Setting} & \textbf{TSR}~$\uparrow$ & \textbf{MR}~$\downarrow$ & \textbf{Net}~$\uparrow$ \\
\midrule
Best-Guess Translation & {94.5\%} & 44.3\% & 0.529 \\
Direct Rejection       & 94.3\% & \textbf{5.8\%} & 0.560 \\
Full System (Ours)     & 94.2\% & 12.1\% & \textbf{0.738} \\
\bottomrule
\end{tabular}
\caption{End-to-end task performance across the three settings on our benchmark. TSR = Translation Success Rate (utility, over the translatable subset); MR = Mistranslation Rate (safety, over all ambiguous policies); Net = Net Task Utility (combined, over all policies). Arrows mark whether higher ($\uparrow$) or lower ($\downarrow$) is better; the best value in each column is bold.}
\label{tab:detector_results}
\end{table}

\begin{table}[t]
\centering
\small
\setlength{\tabcolsep}{4pt}

\resizebox{\columnwidth}{!}{%
\begin{tabular}{lccc}
\toprule
\textbf{Metric} & \textbf{Schema-Free} & \textbf{Template} & \textbf{Ours} \\
\midrule
\textit{Quality Evaluation} \\
\midrule
User Intent Preservation & \textbf{98.1\%} & 91.7\% & 84.3\% \\
Translatability Rate & 26.6\% & 68.9\% & \textbf{87.8\%} \\
\midrule
\textit{Diversity Evaluation} \\
\midrule
Schema Jaccard Diversity & N/A & \textbf{0.55} & 0.49 \\
Semantic Diversity & 0.10 & 0.14 & \textbf{0.19} \\
\bottomrule
\end{tabular}%
}

\caption{Policy disambiguator results with {Sonnet 4.5}, comparing two baselines against \textbf{Ours} (flexible schema-grounded disambiguation): \textbf{Schema-Free} generates rewrites without the DSL schema, and \textbf{Template} fills a fixed per-category ambiguity template with schema-grounded values \citep{niwa-iso-2024-ambignlg}. Results are consistent across all four backbones (Appendix~\ref{sec:backbone_results}, Table~\ref{tab:disambig_results_full}). Schema Jaccard Diversity is N/A for \textbf{Schema-Free}, whose candidates reference no schema elements.}
\label{tab:disambig_results}
\end{table}

\subsection{RQ2: Does Schema-Grounded Exploration Produce Candidates That Preserve User Intention?}
\label{sec:rq2}

We evaluate the disambiguator on the ambiguous subset against two baselines: (1) \textbf{Schema-Free} rewrites policies without the schema, isolating schema grounding; (2) \textbf{Template} adapts the template-based method of \citet{niwa-iso-2024-ambignlg}, where given the schema, it classifies each policy into one of our six ambiguity categories and fills that category's fixed template with schema-grounded values, isolating flexible interpretations from fixed, type-specific templates.
We score candidates on \textbf{quality} (\textbf{User Intent Preservation}: at least one candidate matches the original intent; \textbf{Translatability Rate}: fraction of NL policies that are translatable into Cedar) and \textbf{diversity} (\textbf{Schema Jaccard Diversity} and \textbf{Semantic Diversity}), all defined in Appendix~\ref{sec:metric_defs}. 

Table~\ref{tab:disambig_results} shows a clear progression in whether the recovered interpretations are translatable. \textbf{Schema-Free} candidates read as fluent rewrites and score highest on intent preservation (98.1\%) but are rarely translatable (26.6\%). \textbf{Template}-based method lifts translatability to 68.9\% while intent preservation stays high (91.7\%). Our \textbf{Schema-Grounded} disambiguator grounds in the schema with flexible interpretations and is the most translatable of all (87.8\%), at a modest cost to intent preservation (84.3\%): the gain over \textbf{Template} comes from flexible grounded interpretations, not fixed ambiguity templates.

Grounding on the schema also yields diverse candidates: both schema-aware methods reference substantially different schema elements (Schema Jaccard Diversity 0.55 for \textbf{Template}, 0.49 for \textbf{Ours}) rather than restating one interpretation, and \textbf{Ours} is the most semantically diverse due to flexible interpretations (0.19 vs 0.14 for \textbf{Template}, 0.10 for \textbf{Schema-Free}). Note that the absolute values of Semantic Diversity are small (0.1--0.2) by construction, because all candidates for a given policy are disambiguations of the same underlying rule, so they share the same action, principal, and sentence structure and differ only in the grounded schema attributes. Only relative comparisons across methods are therefore meaningful. Our observations hold across three other LLMs (Appendix~\ref{sec:backbone_results}, Table~\ref{tab:disambig_results_full}).


\begin{table}[t]
\centering
\small
\resizebox{\columnwidth}{!}{
\begin{tabular}{lcc}
\toprule
 & \textbf{MR}~$\downarrow$ & \textbf{User Intent Preservation}~$\uparrow$ \\
\midrule
\texttt{apply\_default}   & \textbf{17.0\%} & \textbf{79.8\%} \\
\texttt{require\_review}  & 22.2\% & 58.9\% \\
\bottomrule
\end{tabular}}
\caption{Quality of the disambiguated policies by adaptive confirmation's decision. Policies for which the system recommends a default (\texttt{apply\_default}) have a lower mistranslation rate and higher user intent preservation than those it escalates for explicit user review (\texttt{require\_review}).}
\label{tab:rq3_breakdown}
\end{table}

\subsection{RQ3: Does Adaptive Confirmation Reduce User Burden?}



Finally, we investigate the effectiveness of the adaptive confirmation component.
By recommending \texttt{apply\_default} when candidate interpretations ground on the same schema attributes and \texttt{require\_review} when they ground on different ones, the system reduces the candidates a user must review by \textbf{28.6\%}. If users further auto-adopt the recommended defaults and confirm only the escalated policies, then the number of policies they must explicitly confirm is reduced by \textbf{88.7\%}.

We further analyzed the quality of the disambiguated policies based on the adaptive confirmation's decision. As shown in Table~\ref{tab:rq3_breakdown}, the auto-adopted disambiguations (\texttt{apply\_default}) are of higher quality than the escalated ones (\texttt{require\_review}), with a lower mistranslation rate (\textbf{17.0\%} vs 22.2\%) and higher user intent preservation (\textbf{79.8\%} vs 58.9\%). In other words, the escalated disambiguations are the ones less aligned with user intent, which are precisely the cases the system defers to the user. This supports our design: the system recommends the disambiguations most likely to match user intent and asks for explicit review only where alignment is least certain.

\section{Conclusion}
\label{sec:conclusion}
In this work, we address the ambiguity detection and disambiguation problem in NL-to-Cedar translation through a two-stage, schema-grounded system.
On our benchmark, our system achieves the highest net task utility, reduces the best-guess mistranslation rate, produces more translatable and diverse candidates than template-based baseline, and reduces user confirmation burden.

\section*{Limitations}
\paragraph{Domain Specificity.}
This work focuses on the Cedar authorization language.
While the semantic space exploration approach is designed to be schema-driven rather than Cedar-specific, the taxonomy, dataset, and evaluation are grounded in Cedar semantics.
Broader validation on other NL-to-formal-language translation tasks (e.g., NL-to-SQL, NL-to-workflow) is left for future work.

\paragraph{Annotation Agreement.}
Inter-annotator agreement on ambiguity labeling was 67.9\%, reflecting the inherent subjectivity of the task (the boundary between a ``vague but translatable'' and a ``genuinely ambiguous'' policy is not always clear-cut).
Our refined taxonomy addresses this by removing categories where annotators consistently disagreed, but the residual uncertainty carries into the ambiguity labels used throughout our evaluation.

\paragraph{LLM-Judged Evaluation.}
Three of our metrics (Mistranslation, User Intent Preservation, and Translatability) rely on LLM judges rather than human raters at scale.
We validate each judge against a human annotator (Appendix~\ref{sec:judge_validation}) and find moderate agreement (Cohen's $\kappa$ between 0.30 and 0.54); because the intent and translatability judges disagree with the human only by being stricter, the rates we report are conservative lower bounds.
In addition, Mistranslation Rate is conditioned on the interpretation each system reports rather than on a hidden user intent, so it measures translation faithfulness rather than intent alignment; the two are reported separately and should not be combined into a single notion of correctness. 
Due to budget limits, this validation is a single-annotator study, and the judges do not perfectly reflect real user preferences on borderline cases.

\paragraph{Translator Dependence.}
Our NL-to-DSL translator is an existing production component that we hold fixed and treat as a black box (Appendix~\ref{sec:setup_details}).
The absolute Translation Success Rate and Mistranslation Rate figures are therefore specific to this translator.
The comparisons across settings are unaffected, since every setting translates with the same component.

\bibliography{references}

\appendix
\section*{Appendix}
\section{Formal Task Definition}
\label{sec:task_formal}

Given an ambiguous NL policy $p$ and a DSL schema $\mathcal{S}$, our goal is to generate a set of $k$ unambiguous NL candidates $\{\hat{p}_1, \ldots, \hat{p}_k\}$ such that: (i) each $\hat{p}_i$ is translatable to the target DSL under $\mathcal{S}$; (ii) the candidates collectively cover semantically distinct interpretations of $p$; and (iii) at least one $\hat{p}_i$ preserves the user's original intent, as evaluated by an evaluator $f_e(p, \hat{p}_i)$.

\section{Cedar Expressiveness Limits}
\label{sec:cedar_limits}

Cedar cannot express policies requiring computation or aggregation (e.g., counting active sessions, regex matching), subjective quality judgments (e.g., whether data ``accurately reflects'' something), or compliance with abstract external rules that have no schema representation (e.g., ``follows organizational security guidelines''). Such policies fall at the boundary of what Cedar can represent and motivate the \emph{Not Translatable} outcome of our ambiguity detector.

\begin{table*}[t]
\centering
\small
\begin{tabular}{p{2.0cm} p{4.4cm} p{3.8cm} p{3.8cm}}
\toprule
\textbf{Category} & \textbf{Description} & \textbf{Unambiguous Example} & \textbf{Ambiguous Variant} \\
\midrule
\texttt{Ambiguous Term}
  & Replaces a concrete entity (e.g., a user type or category) with a vague descriptor.
  & ``Deny access when user role is not `Physician' or `Nurse'\,.''
  & ``Non-clinical staff must not access patient records.'' \\
\midrule
\texttt{Ambiguous Action}
  & Replaces a concrete operation with a vague verb that does not uniquely identify a single DSL operation.
  & ``Staff not with role `physician' must not call update\_patient\_record.''
  & ``Staff not with role `physician' must not modify patient records.'' (``modify'' means \texttt{update}, \texttt{overwrite}, or \texttt{delete}?) \\
\midrule
\texttt{Ambiguous Operation Scope}
  & Replaces a specific operation with a broad category term that spans multiple DSL operations, leaving both the scope and their logical relationship unclear.
  & ``Deny calling transfer() or send() or refund() when amount > \$X.''
  & ``Transactions above \$X are prohibited.'' (``transactions'' cover \texttt{transfer()}, \texttt{send()}, and \texttt{refund()}, should the logic be \texttt{AND} or \texttt{OR}?) \\
\midrule
\texttt{Ambiguous Quantity}
  & Replaces a concrete numeric threshold with a vague quantifier.
  & ``Deny refund when amount exceeds \$1000.''
  & ``The user cannot transfer large amounts of money.'' \\
\midrule
\texttt{Ambiguous Value Requirement}
  & Replaces a concrete value constraint with a vague quality requirement.
  & ``Deny transfer when 2FA token does not start with `EXE'\,.''
  & ``Transactions above \$X must be accompanied by a valid 2FA token.'' \\
\midrule
\texttt{Ambiguous Reference}
  & Replaces concrete conditions with a vague reference to an external rule or policy.
  & ``Deny transfer when amount > 10000 and destination is external accounts.''
  & ``All transactions need to strictly follow company regulations.'' \\
\bottomrule
\end{tabular}
\caption{Six-category ambiguity taxonomy for NL-to-DSL policy translation.}
\label{tab:taxonomy}
\end{table*}

\section{Human Annotation and Taxonomy Refinement}
\label{sec:annotation_details}

We began with 8 candidate ambiguity categories from initial hypothesis generation, and validated them through human annotation. Three expert annotators independently labeled 10 generated policies per category as either genuinely ambiguous or translatable (vague wording but still admits one valid DSL translation). Annotators reached 67.9\% exact-match agreement, reflecting the difficulty of distinguishing genuine ambiguous policies from translatable policies.

According to the human feedback, four categories (\texttt{Ambiguous Quantity}, \texttt{Ambiguous Term}, \texttt{Ambiguous Reference}, and \texttt{Ambiguous Value Requirement}) reliably produced genuinely ambiguous policies. Two categories (\texttt{Ambiguous Action} and \texttt{Ambiguous Operation Scope}) initially showed lower agreement; we refined their definitions and manually re-annotated the affected policies to confirm the updated definitions. The remaining two categories rarely produced genuine ambiguity and were removed, yielding the final six-category taxonomy (Table~\ref{tab:taxonomy}).

\section{Model and Evaluation Configuration}
\label{sec:setup_details}

Unless otherwise noted, this paper uses Claude Sonnet 4.5 \citep{claude_45} for the ambiguity detector and the schema-grounded disambiguator.
In RQ2 (\S\ref{sec:rq2}) we additionally compare disambiguator backbones across four LLMs: Claude Sonnet 4.5 \citep{claude_45}, GPT-OSS 120B \citep{openai2025gptoss120bgptoss20bmodel}, Qwen3 80B-A3B \citep{yang2025qwen3technicalreport}, and MiniMax M2.5 \citep{chen2026minimaxm2seriesminiactivations}.
All components decode greedily at temperature $0$, with one sample per policy. The disambiguator generates two to four candidates per ambiguous policy.

The NL-to-Cedar translator is an existing production component that we hold fixed and treat as a black box. We do not modify, tune, or re-prompt it for any setting, backbone, or ambiguity category. We describe only its interface: it consumes an NL policy and the Cedar schema, and returns either a Cedar policy or a failure. Because it is identical across every configuration we compare, it cannot account for any difference we report between settings, so we do not document its internals.

The three settings share the same NL-to-Cedar translator, the same Cedar schema, and the same benchmark. They differ only in what natural language reaches the translator, which isolates the contribution of each pipeline component.

\begin{itemize}
  \item \textbf{Best-Guess Translation} sends every policy straight to the translator. No ambiguity detection runs, so the translator receives the ambiguous text as written and must commit to some interpretations of it. This setting never declines a policy. It represents the behavior of a system with no explicit detection of ambiguity.
  \item \textbf{Direct Rejection} runs the ambiguity detector first and routes on its label. \emph{Translatable} policies go to the translator. \emph{Ambiguous} and \emph{Not Translatable} policies are returned to the user with an error message and never translated. This setting isolates detection from disambiguation: it shows what detection alone buys, since a policy the detector flags produces no Cedar output at all.
  \item \textbf{Full System} runs the detector, then sends \emph{Ambiguous} policies to the schema-grounded disambiguator and applies adaptive confirmation to its output. For an \texttt{apply\_default} policy, the recommended default is translated and scored as the system's committed policy. For a \texttt{require\_review} policy, the system presents the candidate set instead of committing, so no Cedar policy is produced and the policy is scored as a safe decline. \emph{Translatable} policies go straight to the translator and \emph{Not Translatable} policies are rejected, as in \textbf{Direct Rejection}.
\end{itemize}

Each setting therefore yields one of four outcomes per policy: a correct translation, a mistranslation, a rejection, or (in \textbf{Full System} only) a policy held for user review. Rejections and held policies both score $0$ in Net Task Utility, since neither commits an enforceable policy. Figure~\ref{fig:mr_by_category} shows this outcome distribution by ambiguity category.

\section{Evaluation Metrics}
\label{sec:metric_defs}

\paragraph{Scoring procedure.}
A translatable policy has a single ground-truth Cedar policy. An ambiguous policy admits several readings and has no single ground truth. We therefore score the two subsets with different procedures. A translatable policy counts as a translation success only if it is semantically equivalent to its ground-truth Cedar policy under the CedarAnalyzer\footnote{\url{https://github.com/cedar-policy/cedar/tree/main/cedar-policy-symcc}}, an SMT-based policy-set comparison. An ambiguous policy is scored by LLM judges described below.

\paragraph{Separating resolution from translation.}
The pipeline can fail on an ambiguous policy in two distinct ways. It can resolve the ambiguity to an interpretation the user did not intend. It can also translate the interpretation it committed to into a Cedar policy incorrectly. \textbf{User Intent Preservation} (\S\ref{sec:rq2}) targets the first failure and \textbf{Mistranslation Rate} (\S\ref{sec:rq1}) the second. We keep them apart deliberately. A single combined score would collapse the two failures into one number, and then we could not tell whether the system resolved the ambiguity to an unintended interpretation or translated an acceptable interpretation incorrectly. The two failures call for different fixes, so we measure them separately.

\paragraph{The Mistranslation judge.}
We use an LLM judge to audit the generated Cedar policy against the interpretation the system committed to, not against the original intent. It marks a \emph{genuine mistranslation} only when it detects a concrete, auditable defect: a schema element (entity, attribute, action, or value) that does not exist, a fabricated value (a concrete literal with no basis in the interpretation, the NL, or the schema), a concrete condition that is added, dropped, or reversed, an inverted effect, an unresolved placeholder, or a contradiction of a part of the NL policy that is clearly unambiguous. Narrowing a vague phrase to one plausible concrete interpretation is the system's task, so it counts as a \emph{valid translation} rather than an error. The full prompt is given in Appendix~\ref{sec:prompts}.

Requiring a stated interpretation makes the reference specific, but it also makes the three settings unequal. \textbf{Full System} and \textbf{Direct Rejection} report the interpretations they resolved to. \textbf{Best-Guess Translation} does not disambiguate explicitly, so it is audited against the ambiguous NL policy directly. Part of the gap in Table~\ref{tab:detector_results} may therefore reflect this difference in reference specificity rather than translation quality alone. We therefore interpret Mistranslation Rate as an ordering over the three settings rather than as an absolute measure. Because every setting is scored by the same judge under the same rubric, the ranking is meaningful, but the exact percentages, and the sizes of the gaps between them, are not. Appendix~\ref{sec:judge_validation} reports how often this judge agrees with a human annotator.

\paragraph{Why we do not score against the original policy.}
Every ambiguous policy in our benchmark is derived from an unambiguous one by deleting a concrete element: a threshold, an attribute, or an action (\S\ref{sec:taxonomy}). That element is not recoverable from the ambiguous text. Given \emph{``deny large refunds''} and the schema, no system can determine whether the original threshold was \$1{,}000 or \$10{,}000. Semantic equivalence is exact, so a candidate would count as correct only if it reproduced the deleted element. Scoring candidates against the ground-truth Cedar policy under the CedarAnalyzer would therefore reward guessing \$10{,}000 rather than recovering the right kind of interpretation (e.g., grounding on the \texttt{amount} attribute in the schema). It would also penalize every method for information the input does not contain, so all methods would fail on most policies for reasons unrelated to their quality, and the metric could not separate a good disambiguator from a bad one. We instead ask a weaker but better-posed question: does the candidate set recover the \emph{intention} of the original policy, leaving the unrecoverable element free to take any plausible value? This question is not decidable symbolically, so we evaluate it with an LLM judge under the \textbf{User Intent Preservation} metric given below. The full prompt is given in Appendix~\ref{sec:prompts}.

\paragraph{RQ1: End-to-End Task Performance.}
\begin{itemize}
  \item \textbf{Translation Success Rate} (the utility axis, over the translatable subset) is the fraction of translatable policies whose output is semantically equivalent to the ground-truth Cedar. Rejections and translation failures count as failures.
  \item \textbf{Mistranslation Rate} (the safety axis, over the ambiguous subset) is the fraction of \emph{all} ambiguous policies that are silently mistranslated, meaning the system commits a Cedar policy that the judge marks as a genuine mistranslation (defined above). Because the denominator is the full set of ambiguous policies, declining an ambiguous policy lowers this rate while a wrong translation raises it.
  \item \textbf{Net Task Utility} combines both axes into a single score over the full set of policies. We award $+1$ for each correctly translated policy, $-1$ for each mistranslation, and $0$ for each safe decline, then average across all policies. ``Correctly translated'' is resolved per subset by the procedures above. For a translatable policy it means semantic equivalence to the ground-truth Cedar under the CedarAnalyzer. For an ambiguous policy it means the judge labels the committed Cedar a valid translation of the interpretation the system resolved to. The score ranges from $-1$ to $1$, rewarding correct translations, penalizing harmful mistranslations, and treating declines as neutral. The ambiguous half of the score inherits the reference asymmetry noted above, so Net Task Utility should likewise be read comparatively.
\end{itemize}

\paragraph{RQ2: Disambiguation Candidate Quality and Diversity.}
\begin{itemize}
  \item \textbf{User Intent Preservation} is the fraction of ambiguous policies for which at least one generated candidate matches the original intent, as judged by an LLM. The judge receives the original unambiguous policy as the reference, the schema, and one candidate. It follows an explicit five-step procedure: enumerate the candidate's effect, principal, action, and conditions; enumerate the reference's constraints; match them; check whether any unmatched constraint is expressible in the schema at all; and only then assign a label. The rubric also enumerates what does \emph{not} count as misalignment: narrowing an action or a vague term to a concrete one, omitting an unqualified generic principal, and reading ``any/all/every $X$'' as the absence of a constraint. The judge therefore cannot penalize commitment to a concrete reading as such. The criterion is set-level: a policy counts as intent-preserving if at least one of its candidates is labeled aligned. This is the quantity a user selecting from the candidate set would experience. The full prompt is given in Appendix~\ref{sec:prompts}.
  \item \textbf{Translatability Rate} is the fraction of candidates that can be successfully translated into Cedar policies, also judged by an LLM which shares the same prompt with the ambigutity detector.
  \item \textbf{Schema Jaccard Diversity} is $1$ minus the average pairwise Jaccard similarity between the sets of schema elements (attributes, actions, and values) that a policy's candidates reference. It captures whether candidates commit to genuinely different parts of the schema rather than restating on the same set of elements. It ranges over $[0, 1]$, where higher values indicate candidates that ground to more distinct schema elements ($0$ = identical references, $1$ = no overlapping references). It is undefined for the \textbf{Schema-Free} baseline (reported as N/A), whose candidates reference no schema elements.
  \item \textbf{Semantic Diversity} is the average pairwise cosine distance between candidate embeddings, computed with the Amazon Titan Text Embeddings v2 model \citep{titan_embeddings}. It indicates whether candidates are semantically distinct rather than surface-level paraphrases. It is computed as $1$ minus cosine similarity. Sentence embeddings are non-negative in practice, so it effectively ranges over $[0, 1]$, where higher values indicate more semantically distinct candidates ($0$ = identical embeddings). The absolute values are small (0.1--0.2) by construction, because all candidates for a given policy are disambiguations of the same underlying rule, so they share the same action, principal, and sentence structure and differ only in the grounded schema attributes. Only relative comparisons across settings are therefore meaningful.
\end{itemize}

\begin{table*}[t]
\centering
\small
\begin{tabular}{lccc}
\toprule
Candidate Judge & Mistranslation & User Intent Preservation & Translatability \\
\midrule
Sonnet 4.5     & \textbf{0.44} [0.26, 0.61] & 0.30 [0.14, 0.46] & 0.54 [0.39, 0.69] \\
GPT-OSS 120B   & 0.12 [-0.06, 0.29] & 0.16 [-0.03, 0.35] & \textbf{0.76} [0.60, 0.89] \\
Qwen3 80B-A3B  & 0.02 [-0.09, 0.14] & \textbf{0.40} [0.18, 0.60] & 0.42 [0.20, 0.62] \\
MiniMax M2.5   & 0.02 [-0.09, 0.13] & 0.16 [-0.05, 0.37] & 0.68 [0.50, 0.83] \\
\bottomrule
\end{tabular}
\caption{Judge selection: Cohen's $\kappa$ (with bootstrap 95\% CI) between each
candidate judge and the human annotator, on a class-balanced 100-item sample per
metric (blind to the judge's verdict). Best per metric in bold.}
\label{tab:judge_validation}
\end{table*}

\paragraph{RQ3: User Burden.}
Adaptive confirmation lowers user burden in two ways, so we report two reductions. Each is computed as $(b-a)/b$, where $b$ is the count a user faces without adaptive confirmation and $a$ is the count with it. The two metrics differ in what they count and in how much the user is assumed to trust the recommended default.
\begin{itemize}
  \item \textbf{Candidate Review Reduction} counts the candidate interpretations put in front of the user. Without adaptive confirmation, every candidate of every policy is shown ($b$). With it, a \texttt{apply\_default} policy shows only its single recommended default, and a \texttt{require\_review} policy shows its full candidate set ($a$). This is the saving for a user who still inspects each recommended default before accepting it.
  \item \textbf{Confirmation Reduction} counts the policies on which the user must take a confirmation action. Without adaptive confirmation, every disambiguated policy needs one confirmation ($b$). With it, the user auto-adopts the recommended defaults, so \texttt{apply\_default} policies need none and only \texttt{require\_review} policies are confirmed ($a$). This is the saving for a user who trusts the defaults and intervenes only where the system escalates.
\end{itemize}
To analyze the quality of the disambiguated policies by the disambiguator's decision (Table~\ref{tab:rq3_breakdown}), we score each group with the \textbf{Mistranslation Rate} and \textbf{User Intent Preservation} judges. \textbf{User Intent Preservation} is applied differently here than in RQ2. In RQ2 it is a set-level coverage metric, crediting a policy if \emph{at least one} of its candidates matches the original intent. In RQ3 it evaluates the single interpretation the system recommends for each policy, the default it would auto-adopt, and asks whether that specific choice matches intent. The RQ3 criterion is therefore stricter, so its rates are lower than the set-level RQ2 ones.

\section{LLM Judge Selection with Human Validation}
\label{sec:judge_validation}

Three of our metrics (Mistranslation, User Intent Preservation, and Translatability) are decided by an LLM judge. Rather than default to the system backbone, we \emph{select} each judge by agreement with a human annotator. We treat all four LLMs used in RQ2 as candidate judges: Sonnet~4.5, GPT-OSS 120B, Qwen3 80B-A3B, and MiniMax M2.5. For each metric we draw a class-balanced sample of 100 cached verdicts, 50 per label, so that chance-corrected agreement is not dominated by the majority class. A single expert annotator relabels every item blind to the judge's verdict, using the same rubric the judge received, and every candidate judge is then scored against these same human labels. Because the labels are categorical, we report Cohen's $\kappa$ \citep{doi:10.1177/001316446002000104} with a bootstrap 95\% confidence interval.


Table~\ref{tab:judge_validation} shows the agreement with human annotations across 4 judges on 3 metrics. On \textbf{Mistranslation}, Sonnet~4.5 is the only viable judge. It reaches moderate agreement ($\kappa = 0.44$, interval excluding $0$) while all three alternatives are statistically indistinguishable from chance ($\kappa \le 0.12$, with intervals spanning $0$). On \textbf{Translatability}, every candidate agrees at least moderately and GPT-OSS 120B agrees most ($\kappa = 0.76$ versus $0.54$ for Sonnet~4.5), so we adopt it, though its interval overlaps those of Sonnet~4.5 and MiniMax M2.5. On \textbf{User Intent Preservation}, no candidate agrees well. Qwen3 80B-A3B has the highest point estimate ($0.40$) but its interval overlaps Sonnet's ($0.30$) almost entirely, and Qwen3 is near chance on Mistranslation, so we keep Sonnet~4.5 rather than adopt an otherwise unreliable judge. We therefore use \textbf{Sonnet~4.5 for Mistranslation and User Intent Preservation, and GPT-OSS 120B for Translatability}.

The Mistranslation judge's disagreements are balanced across the two labels, so it adds variance rather than a directional bias. We therefore read Mistranslation Rate as an ordering over settings rather than as a set of calibrated absolute values.
The intent judge errs in one direction. It is consistently \emph{stricter} than the annotator, flagging as misaligned many candidates the annotator accepted and almost never the reverse. It therefore \emph{under}-counts intent preservation, so our reported rate (84.3\%, \S\ref{sec:rq2}) is a conservative lower bound.

\begin{table*}[t]
\centering
\small
\setlength{\tabcolsep}{4pt}
\resizebox{\textwidth}{!}{%
\begin{tabular}{p{3.3cm}cccccccccccc}
\toprule
& \multicolumn{3}{c}{\textit{Sonnet 4.5}} & \multicolumn{3}{c}{\textit{GPT-OSS 120B}} & \multicolumn{3}{c}{\textit{Qwen3 80B-A3B}} & \multicolumn{3}{c}{\textit{MiniMax M2.5}} \\
\cmidrule(lr){2-4} \cmidrule(lr){5-7} \cmidrule(lr){8-10} \cmidrule(lr){11-13}
\textbf{Metric} & \textbf{Schema-Free} & \textbf{Template} & \textbf{Ours} & \textbf{Schema-Free} & \textbf{Template} & \textbf{Ours} & \textbf{Schema-Free} & \textbf{Template} & \textbf{Ours} & \textbf{Schema-Free} & \textbf{Template} & \textbf{Ours} \\
\midrule
\textit{Quality Evaluation} \\
\midrule
User Intent Preservation & 98.1\% & 91.7\% & 84.3\% & 96.5\% & 81.0\% & 82.6\% & 98.0\% & 77.7\% & 76.3\% & 98.2\% & 90.0\% & 83.5\% \\
Translatability Rate & 26.6\% & 68.9\% & 87.8\% & 25.9\% & 60.0\% & 97.1\% & 26.9\% & 46.1\% & 73.6\% & 27.9\% & 63.3\% & 87.0\% \\
\midrule
\textit{Diversity Evaluation} \\
\midrule
Schema Jaccard Diversity & N/A & 0.55 & 0.49 & N/A & 0.43 & 0.58 & N/A & 0.51 & 0.66 & N/A & 0.66 & 0.58 \\
Semantic Diversity & 0.10 & 0.14 & 0.19 & 0.18 & 0.10 & 0.19 & 0.12 & 0.10 & 0.22 & 0.14 & 0.12 & 0.18 \\
\bottomrule
\end{tabular}%
}
\caption{Policy disambiguator results across four LLMs on the ambiguous subset, for the
\textbf{Schema-Free} (rewrites without the DSL schema,), \textbf{Template} (schema-aware template-filling adapted from~\citet{niwa-iso-2024-ambignlg}), and \textbf{Ours} (schema-grounded flexible interpretations) methods. Schema Jaccard Diversity is N/A for \textbf{Schema-Free}, whose candidates reference no schema elements.}
\label{tab:disambig_results_full}
\end{table*}

\section{System Performance Across Ambiguity Categories}
\label{sec:per_category}

Figure~\ref{fig:mr_by_category} breaks the outcomes down by ambiguity category for \textbf{Best-Guess Translation} and \textbf{Full System}. \textbf{Full System} lowers the mistranslation rate in every category. The largest reductions come on the categories where \textbf{Best-Guess Translation} errs most: Ambiguous Quantity falls from 62.7\% to 12.7\%, Ambiguous Value Requirement from 57.9\% to 15.3\%, and Ambiguous Term from 55.1\% to 15.7\%. For these categories, translation success rises at the same time (for example, Ambiguous Value Requirement goes from 42.1\% to 79.0\%), so disambiguation turns policies that would be silently mistranslated into correct ones rather than just declining them. Ambiguous Action is already the easiest category for \textbf{Best-Guess Translation} (25.2\% mistranslation), so it changes little. Ambiguous Reference is the exception: it is the hardest category, with 61.6\% mistranslation under \textbf{Best-Guess Translation}. Because \textbf{Full System} cannot resolve most references, it declines or flags 72.2\% of these policies instead of guessing. This cuts mistranslation to 3.6\% but lowers translation success to 24.3\%, trading utility for safety where a mistranslation is most likely.

\section{Disambiguation Results Across LLMs}
\label{sec:backbone_results}

Table~\ref{tab:disambig_results_full} reports the full RQ2 comparison across four LLMs (Claude Sonnet 4.5 \citep{claude_45}, GPT-OSS 120B \citep{openai2025gptoss120bgptoss20bmodel}, Qwen3 80B-A3B \citep{yang2025qwen3technicalreport}, and MiniMax M2.5 \citep{chen2026minimaxm2seriesminiactivations}), where \textbf{Ours} denotes our schema-grounded disambiguator. The pattern reported in Section~\ref{sec:rq2} holds for every LLM backbone.

\paragraph{Translatability.}
The ordering \textbf{Ours} $>$ \textbf{Template} $>$ \textbf{Schema-Free} holds on all four models. \textbf{Schema-Free} candidates are fluent rewrites but are rarely translatable into Cedar (25.9--27.9\%), because they ground to no schema element. Filling fixed ambiguity category templates with schema values lifts translatability to 46.1--68.9\%. Flexible schema-grounded interpretations lift it further to 73.6--97.1\%, ahead of \textbf{Template} on every model. The gain therefore comes from grounding flexibly in the schema, not from any single model.

\paragraph{User Intent Preservation.}
\textbf{Schema-Free} scores highest on every model (96.5--98.2\%). This is partly a side effect of \emph{not} resolving the ambiguity: a candidate that stays vague still matches the vague original, so the judge accepts it even though it cannot be grounded to a policy (Appendix~\ref{sec:judge_validation}). The two schema-aware methods commit to concrete interpretations and therefore score lower, \textbf{Template} at 77.7--91.7\% and \textbf{Ours} at 76.3--84.3\%. Neither dominates the other. \textbf{Template} is higher on Sonnet 4.5 (91.7\% versus 84.3\%) and MiniMax M2.5 (90.0\% versus 83.5\%), while the two differ by less than 2 points on GPT-OSS 120B and Qwen3 80B-A3B. What separates them is translatability, not intent preservation: \textbf{Ours} recovers the intent in a form that can be better enforced.

\paragraph{Diversity.}
\textbf{Ours} is the most semantically diverse method on all four models (0.18--0.22), above both baselines in each case, though only marginally above \textbf{Schema-Free} on GPT-OSS 120B (0.19 versus 0.18). On Schema Jaccard Diversity the two schema-aware methods are comparable and neither dominates (\textbf{Ours} 0.49--0.66, \textbf{Template} 0.43--0.66); both spread their candidates over different parts of the schema rather than restating one interpretation. This metric is undefined for \textbf{Schema-Free}, whose candidates ground to no schema elements, the same limitation that makes them untranslatable. The absolute Semantic Diversity values are small (0.1--0.2) by construction: all candidates for a policy are disambiguations of the same rule, so they share the same action, principal, and sentence structure and differ only in the grounded schema attributes. Only relative comparisons are therefore meaningful. Together these results indicate that the diversity comes from grounding in the schema, not from lexical variation.

\paragraph{LLM Sensitivity.}
The LLM backbone changes the size of the gains, not their direction. Qwen3 80B-A3B is the weakest disambiguator for \textbf{Ours} (73.6\% translatability, 76.3\% intent preservation) and GPT-OSS 120B the strongest on translatability (97.1\%). \textbf{Ours} nonetheless leads \textbf{Template} on both Translatability Rate and Semantic Diversity for all four LLMs.

\section{LLM Judge Prompts}
\label{sec:prompts}

For reproducibility, we list the prompts used by our LLM judges. Curly-brace tokens (e.g., \texttt{\{schema\}}) are placeholders filled at inference time. Each judge returns a single JSON object, which we parse for the reported label.

The Mistranslation judge checks whether the system's Cedar output faithfully encodes the disambiguated candidate it committed to, labeling it a valid translation or a genuine mistranslation.
\tcbinputlisting{promptbox, title={Mistranslation Rate Judge (RQ1)}, listing file={prompts/mr_disambiguation_judge.txt}}

The User Intent Preservation judge labels a disambiguation candidate as aligned or misaligned with the original ambiguous policy.
\tcbinputlisting{promptbox, title={User Intent Preservation Judge (RQ2)}, listing file={prompts/user_intent_preservation_judge.txt}}

\end{document}